\PassOptionsToPackage{table}{xcolor}

\documentclass[10pt,twocolumn,letterpaper]{article}

\usepackage[pagenumbers]{cvpr} %

\usepackage{amsmath,amsfonts,bm}

\def\eqref#1{equation~\ref{#1}}

\def\1{\bm{1}}

\def\vc{{\bm{c}}}

\def\ve{{\bm{e}}}
\def\vf{{\bm{f}}}

\def\vq{{\bm{q}}}

\def\vy{{\bm{y}}}
\def\vz{{\bm{z}}}

\def\mE{{\bm{E}}}

\def\mM{{\bm{M}}}

\def\mQ{{\bm{Q}}}

\def\mS{{\bm{S}}}
\def\mT{{\bm{T}}}

\def\mW{{\bm{W}}}

\def\mZ{{\bm{Z}}}

\DeclareMathAlphabet{\mathsfit}{\encodingdefault}{\sfdefault}{m}{sl}
\SetMathAlphabet{\mathsfit}{bold}{\encodingdefault}{\sfdefault}{bx}{n}
\newcommand{\tens}[1]{\bm{\mathsfit{#1}}}

\def\tF{{\tens{F}}}

\def\tV{{\tens{V}}}

\newcommand{\Ls}{\mathcal{L}}
\newcommand{\R}{\mathbb{R}}

\usepackage{accsupp}
\usepackage{xspace}
\usepackage{graphicx}
\usepackage{multirow}
\usepackage{verbatim}
\usepackage{url}
\usepackage{booktabs}
\usepackage{amssymb}
\usepackage{pifont}
\usepackage{color}

\usepackage{tikz}
\usepackage{nicefrac}

\AtBeginDocument{%
  \renewcommand{\ref}[1]{{\color{red}\bfseries\Large [USE \textbackslash cref\{\detokenize{#1}\} INSTEAD OF \textbackslash ref]}}%
}

\definecolor{cvprblue}{rgb}{0.21,0.49,0.74}
\usepackage[pagebackref,breaklinks,colorlinks,allcolors=cvprblue]{hyperref}

\usepackage[capitalize]{cleveref}
\crefname{Figure}{Fig.}{Figs.}
\crefname{figure}{Fig.}{Figs.}
\crefname{section}{Sec.}{Secs.}
\Crefname{section}{Section}{Sections}
\Crefname{table}{Table}{Tables}
\crefname{table}{Tab.}{Tabs.}
\crefname{algorithm}{Alg.}{Algs.}

\title{One \arrow \raisebox{-0.12\height}{\includegraphics[height=1.3\fontcharht\font`W]{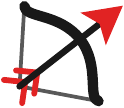}}, Every Target:
Unified 4D Reconstruction and Recognition}

\author{Jasper Uijlings$^\dagger$, Stefano Pellegrini$^\dagger$, Anthony Sherbondy$^\dagger$, Victor Barberteguy, \\
Guillaume Le Moing, Sebastian Koch, Cordelia Schmid, Mehdi S. M. Sajjadi \\
{$\dagger$ Equal contribution} \\
\hspace{0.1cm}\textbf{Google DeepMind} \\
\texttt{\{jrru,peste,tonysherbondy\}@google.com} \\
}

\begin{document}

\providetoggle{showcomments}
\settoggle{showcomments}{true} %

\iftoggle{showcomments}{%
    \newcommand{\jasper}[1]{\textcolor{violet}{[J]: #1}}
    \newcommand{\peste}[1]{\textcolor{RedOrange}{[S]: #1}}
    \newcommand{\tony}[1]{\textcolor{RoyalPurple}{[T]: #1}}
    \newcommand{\me}[1]{\textcolor{magenta}{[M]: #1}}
    \newcommand{\victor}[1]{\textcolor{NavyBlue}{[V]: #1}}
    \newcommand{\guillaume}[1]{\textcolor{Brown}{[G]: #1}}
    \newcommand{\sebastian}[1]{\textcolor{ForestGreen}{[Seb]: #1}}
    \newcommand{\cs}[1]{\textcolor{OliveGreen}{[C]: #1}}
    \newcommand{\changed}[1]{#1}
}{%
    \newcommand{\changed}[1]{#1}
    \newcommand{\jasper}[2][]{}
    \newcommand{\peste}[2][]{}
    \newcommand{\tony}[2][]{}
    \newcommand{\guillaume}[2][]{}
    \newcommand{\me}[2][]{}
    \newcommand{\victor}[2][]{}
    \newcommand{\sebastian}[2][]{}
    \newcommand{\cs}[2][]{}
}

\DeclareRobustCommand{\arrow}{%
  \texorpdfstring{%
    \mbox{%
      \BeginAccSupp{method=escape,ActualText=4RROW}%
        4RROV\kern-0.40emV%
      \EndAccSupp{}%
    }%
  }{4RROW}%
  \xspace%
}

\newcommand{\para}[1]{\noindent\textbf{#1}}
\def\vtau{{\bm{\tau}}}

\newcommand{\nocap}{\textcolor{BrickRed}{\scalebox{1.1}{$\boldsymbol{\times}$}}}

\definecolor{MatGreen}{HTML}{2E7D32}
\definecolor{MatRed}{HTML}{C62828}
\definecolor{CBTeal}{HTML}{00897B}      %
\definecolor{CBOrange}{HTML}{D84315}    %
\newcommand{\cmarkCB}{\textcolor{CBTeal}{\ding{52}}}
\newcommand{\xmarkCB}{\textcolor{CBOrange}{\ding{56}}}
\newcommand{\cmarkFABadge}{\textcolor{CBTeal}{\ding{52}}}
\newcommand{\xmarkFABadge}{\textcolor{CBOrange}{\ding{56}}}
\newcommand{\xmarkResult}{--}
\newcommand{\cmarkResult}{--}

\maketitle

\begin{abstract}
Feedforward models have recently advanced 4D geometric reconstruction from dynamic video, while separate lines of work incorporate semantics into static 3D scenes. However, unifying dynamic geometry, tracking, and object recognition in a single feedforward network remains unaddressed.
We introduce \arrow, a unified model that jointly performs 4D reconstruction, 3D point tracking, and video instance segmentation from a single monocular video. 
By tightly coupling dense point trajectories with sequence-level instance masks across variable frame counts, \arrow isolates dynamic objects and aggregates their visible observations over time into dense, multi-view 3D reconstructions frozen at any chosen timestamp.
On joint geometry and instance recognition, \arrow establishes a dynamic benchmark on the Waymo Open dataset, more than doubling the performance of a prior joint architecture, while also improving 3D mIoU on static ScanNet++.
Furthermore, our single unified model improves upon prior state-of-the-art 3D point tracking (TAPVid-3D) while maintaining competitive 4D reconstruction and rivaling specialized 2D video instance segmentation systems across OVIS and YouTube-VIS.
\end{abstract}

\section{Introduction}

Understanding dynamic real-world scenes from monocular video requires simultaneously recovering 3D geometry, object motion, and semantic identity.
Recent feedforward models have made rapid progress on reconstructing 3D geometry and motion in dynamic videos~\citep{chen2025easi3r, wang2026vggt_omega, zhang2026d4rt}, while an orthogonal line of work imbues static 3D reconstructions with semantic and instance labels~\citep{barberteguy2026pano3d, li_iggt:_2025, koch2025unite}.
However, existing methods treat dynamic geometry and object recognition separately, leaving them unable to parse moving, occluding objects in 4D.

To bridge this gap, we propose a unified feedforward architecture that jointly models 4D geometry, point tracking, and object instance recognition.
We model dynamics by building upon the point-based query mechanism of D4RT~\citep{zhang2026d4rt}, whose explicit, continuous point trajectories offer a scalable formulation naturally suited for isolating and tracking \emph{objects} through time.
Simultaneously, for rich semantic representations, we build on an image-pretrained DINOv3 backbone~\citep{simeoni2025dinov3} and adapt its architecture to video, enabling spatio-temporal reasoning while preserving its pre-trained visual features.

\ifdefined\teaserW\else\newlength{\teaserW}\fi
\definecolor{teaserPanel}{gray}{0.94}
\definecolor{teaserLabel}{gray}{0.0}
\begin{figure}[!t]
  \centering
  \setlength{\teaserW}{0.1987\linewidth}
  \begin{tikzpicture}[x=\teaserW, y=\teaserW,
      panel/.style={fill=teaserPanel, rounded corners=4pt, draw=none},
      lbl/.style={anchor=west, inner sep=0pt, font=\footnotesize\bfseries, text=teaserLabel},
      sub/.style={anchor=east, inner sep=0pt, font=\scriptsize, text=teaserLabel},
      img/.style={anchor=north west, inner sep=0pt},
      badgeDark/.style={anchor=north west, inner sep=1.2pt, rounded corners=1.5pt, fill=white,
        fill opacity=0.85, text opacity=1, text=black, font=\scriptsize},
      badgeLight/.style={anchor=north west, inner sep=1.2pt, font=\scriptsize, text=teaserLabel},
      name/.style={anchor=center, inner sep=0pt, font=\Large\bfseries, text=teaserLabel}]
    \fill[panel] (0,0) rectangle (3.1800,-1.2800);
    \fill[panel] (0,-1.3500) rectangle (3.1800,-2.6300);
    \fill[panel] (3.2500,0) rectangle (5.0329,-2.6300);
    \node[lbl] at (0.0550,-0.1300) {2D segmentation};
    \node[lbl] at (0.0550,-1.4800) {Segmented 3D points};
    \node[lbl] at (3.3050,-0.1300) {Complete 4D object};
    \node[sub] at (3.1250,-1.4800) {per frame};
    \node[sub, anchor=west] at (3.3050,-0.2700) {all frames, frozen at $t{=}T/2$};
    \node[img] at (0.0550,-0.2250) {\includegraphics[width=\teaserW]{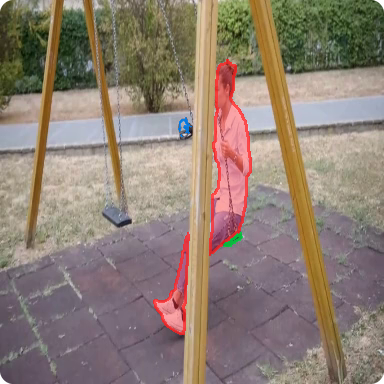}};
    \node[badgeDark] at (0.0900,-0.2600) {$t{=}1$};
    \node[img] at (1.0900,-0.2250) {\includegraphics[width=\teaserW]{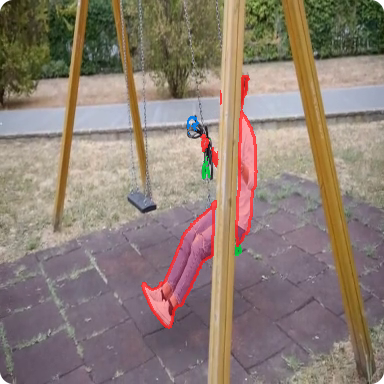}};
    \node[badgeDark] at (1.1250,-0.2600) {$t{=}T/2$};
    \node[img] at (2.1250,-0.2250) {\includegraphics[width=\teaserW]{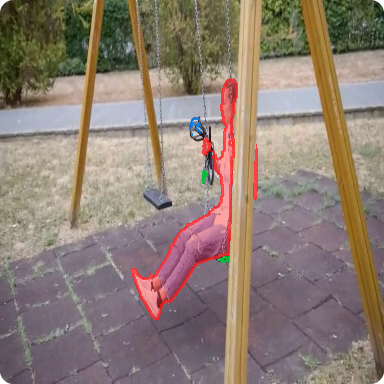}};
    \node[badgeDark] at (2.1600,-0.2600) {$t{=}T$};
    \node[img] at (0.0550,-1.5750) {\includegraphics[width=\teaserW]{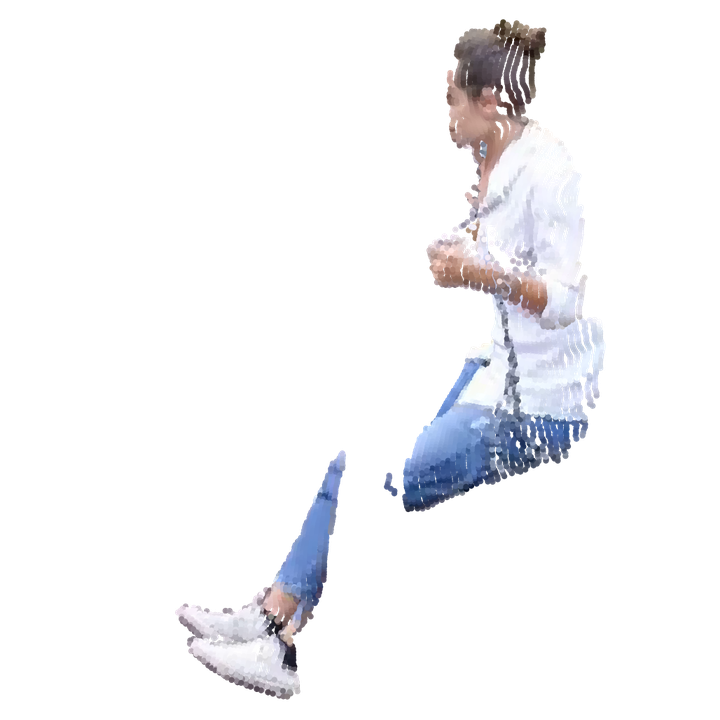}};
    \node[badgeLight] at (0.0900,-1.6100) {$t{=}1$};
    \node[img] at (1.0900,-1.5750) {\includegraphics[width=\teaserW]{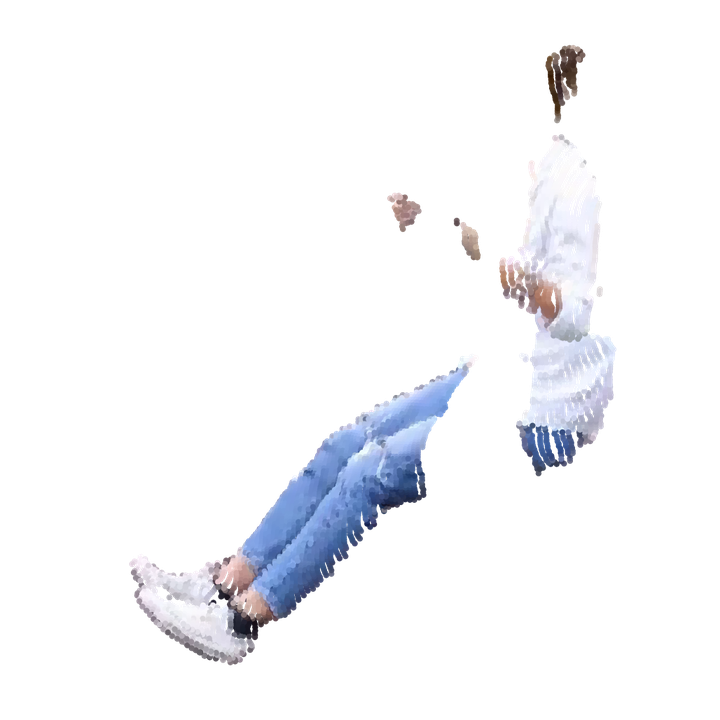}};
    \node[badgeLight] at (1.1250,-1.6100) {$t{=}T/2$};
    \node[img] at (2.1250,-1.5750) {\includegraphics[width=\teaserW]{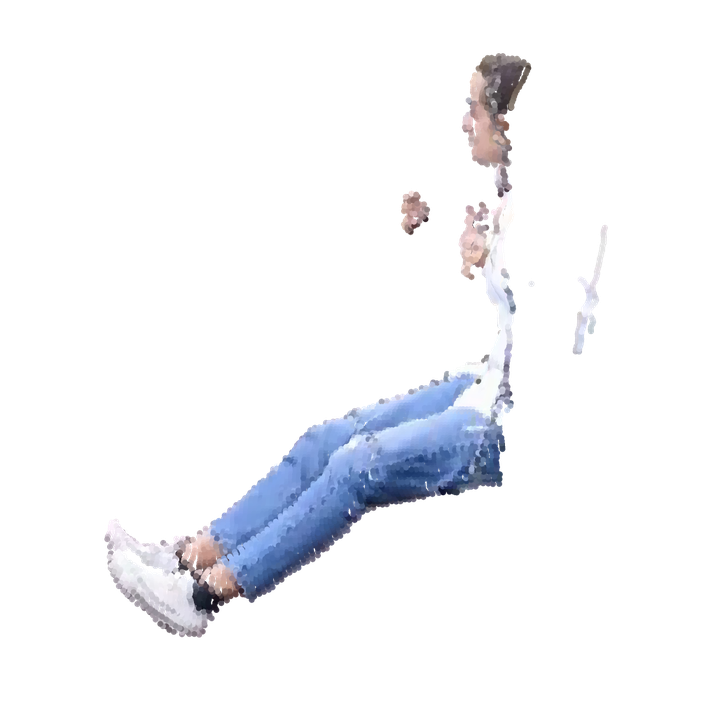}};
    \node[badgeLight] at (2.1600,-1.6100) {$t{=}T$};
    \node[img] at (3.3050,-0.3550) {\includegraphics[height=2.2200\teaserW]{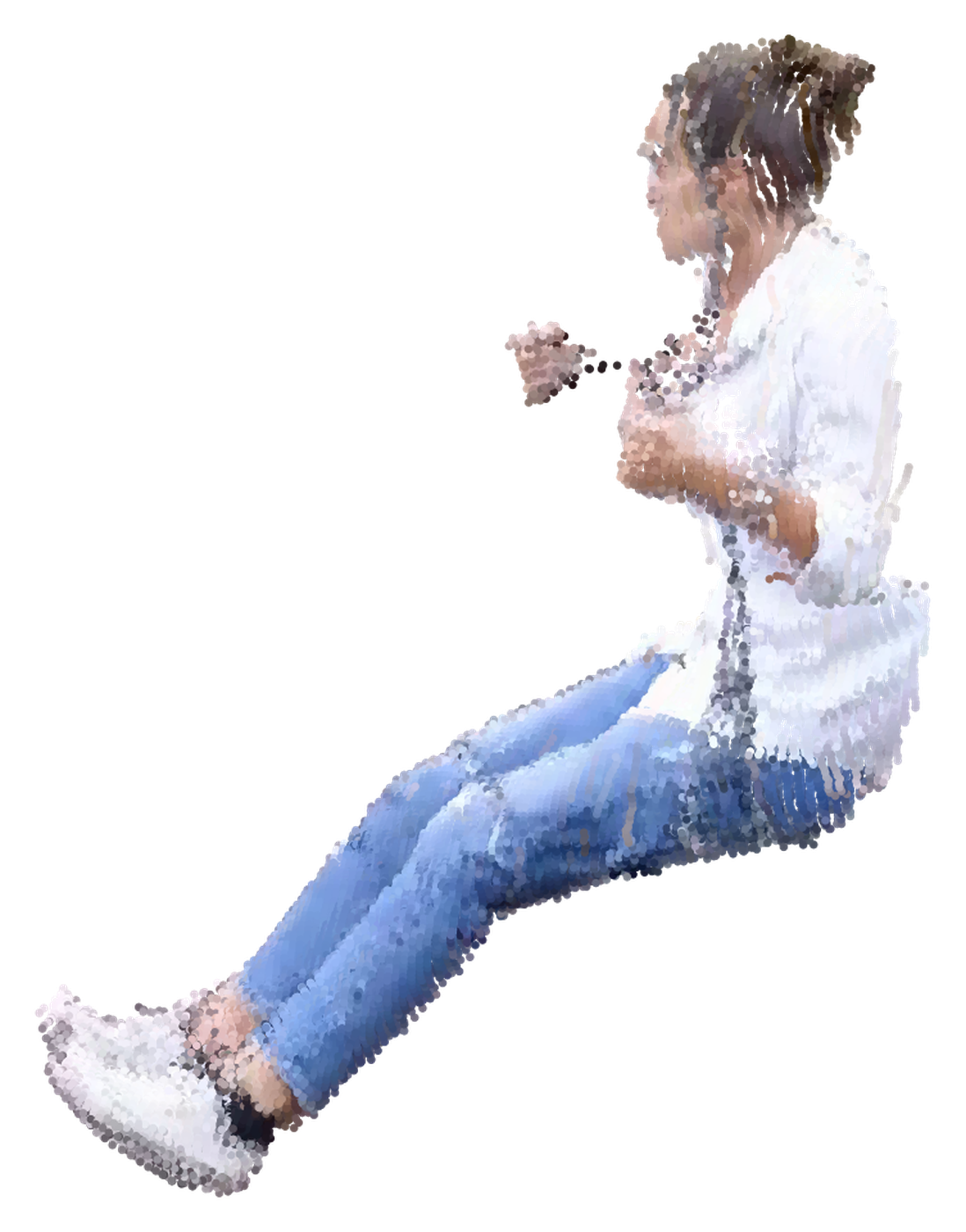}};
    \node[name] at (3.7965,-1.4650) {\small \arrow};
  \end{tikzpicture}
  \caption{\textbf{\arrow} enables a multi-view reconstruction of a dynamic subject in 4D from monocular video by combining tracking and segmentation. The result is a dense 4D reconstruction, even though there is no single frame in which the person is fully visible. See also \url{https://google-deepmind.github.io/arrow}}
  \label{fig:teaser}
\end{figure}

We introduce \textbf{\arrow}: \textbf{4}D \textbf{R}econstruction and \textbf{R}ecognition of \textbf{O}bjects in \textbf{V}ariable-length \textbf{V}ideos.
To the best of our knowledge, \arrow is the first method that jointly tracks points, segments object instances, and reconstructs dynamic 4D scenes within a single unified feedforward network.
By tightly coupling geometry, motion, and semantics, \arrow enables capabilities that neither pure reconstruction nor recognition models can achieve alone (\cref{fig:teaser}).
Consider a dynamic sequence of a woman on a swing: because she is partially occluded in every frame, no single view captures her entire shape.
Because \arrow simultaneously segments the object instance, tracks points over time, and predicts 3D geometry, it can aggregate visible points from \emph{dynamic objects} across \emph{all} video frames and map them into the coordinate system of any chosen reference frame at any chosen time.
Thus, from a single monocular video, our model tracks the woman's full 3D motion over time and resolves frame-specific occlusions to recover a dense, multi-view point cloud ``frozen in time'' at any chosen timestamp.

We evaluate \arrow across three complementary settings: dynamic 4D scenes, static 3D benchmarks, and 2D Video Instance Segmentation (VIS).
Because joint evaluation protocols for dynamic 4D reconstruction and recognition are not yet established, we propose a Depth-Aware AP (DAP) metric and introduce a benchmark on the Waymo Open dataset~\citep{waymo}, demonstrating the importance of modeling temporal dynamics over static-scene formulations.
We further evaluate our unified representations against prior joint models on static ScanNet++~\citep{yeshwanthliu2023scannetpp} and against specialized 2D segmentation architectures on standard VIS benchmarks.

\noindent Our key contributions are:
\begin{itemize}[leftmargin=*, itemsep=2pt, topsep=3pt]
\item[(i)] We introduce \arrow, the first unified feedforward model to jointly perform 4D reconstruction, 3D point tracking, and video instance segmentation, enabling both full 4D motion tracking of dynamic objects and multi-view 3D reconstruction frozen at any chosen timestamp.
\item[(ii)] We introduce object-segmentation instance queries compatible with point-wise querying, redesign point queries to support variable frame counts at inference, and adapt the image-pretrained DINOv3 encoder into a time-aware 4D video encoder.
\item[(iii)] Empirically, \arrow achieves strong joint geometry and instance recognition across both dynamic (Waymo Open) and static (ScanNet++) scenes, advances state-of-the-art 3D point tracking, and delivers competitive 4D reconstruction and video instance segmentation (OVIS, YouTube-VIS) within a single unified architecture.
\end{itemize}

\section{Related Work}

\para{Feedforward Reconstruction Models (FRMs).}
DUSt3R~\citep{wang2024dust3r} and MASt3R~\citep{leroy2024grounding} successfully pioneered 3D reconstruction as a dense feedforward regression problem for pairs of unposed views of a static scene. MUSt3R~\citep{cabon2025must3r}, VGGT~\citep{wang2025vggt}, and $\pi^3$~\citep{wang2025pi3} generalized this to multi-view reconstruction. To handle longer videos, MUSt3R~\citep{cabon2025must3r}, CUT3R~\citep{wang2025cut3r}, and STream3R~\citep{lan2026stream3r} used causal streaming transformer architectures. To adapt these methods to dynamic videos, Easi3R~\citep{chen2025easi3r} and VGGT4D~\citep{Hu2025VGGT4DMM} demonstrate that DUSt3R and VGGT can be adapted to dynamic scenes without retraining by inferring motion from their attention maps.
MonST3R~\citep{zhang2024monst3r} trains on dynamic scenes but explicitly masks out dynamic objects to handle camera pose reconstruction. 
VGGT-$\Omega$~\citep{wang2026vggt_omega} and Depth Anything 3 (DA3)~\citep{lin2025depth_anything_3} sidestep this problem by directly predicting camera pose. In MonST3R, VGGT-$\Omega$, and DA3, 3D point or depth prediction is done at the time of each input frame hence explicitly modeling dynamics is unnecessary.
Instead, DynamicVGGT~\citep{he2026dynamicvggt} explicitly handles moving objects by predicting point motion and by introducing a dynamic reconstruction task based on Gaussian Splatting~\citep{kerbl2023gaussiansplat}. All these models operate under a dense prediction paradigm using DPT heads~\citep{ranftl2021vision_dpt}.

Recently, D4RT~\citep{zhang2026d4rt} reconceptualizes 4D dynamic reconstruction as on-demand pointwise querying~\citep{srt, jaegle2021perceiver}.  This results in computationally efficient training compared to dense prediction and is more efficient for sparse inference tasks such as point tracking and camera pose estimation from points. Moreover, their queries explicitly handle dynamic objects by enabling querying the 3D coordinate of a pixel at \emph{any specified} time in the coordinate system of any given frame in the video, which by design enables tracking. Our work builds upon D4RT's pointwise query mechanisms since it naturally deals with dynamic scenes with moving objects. We demonstrate how pointwise querying can be extended to recognition and show which changes enable their pointwise query mechanism to work for variable-length videos.

\para{Recognition.} Video Instance Segmentation (VIS) requires joint detection, segmentation, and temporal tracking of object instances. Instead of building video-specific decoders from scratch, many modern VIS methods apply Mask2Former~\citep{cheng2022masked} per-frame and use transformer modules and temporal memory mechanisms to merge and track instance queries across time, as exemplified by VITA~\citep{heo2022vita}, DVIS++~\citep{zhang2025dvis++}, and LOMM~\citep{lee2025lomm}.
Most of these methods employ ViT-Adapters~\citep{chen2022vitadapter}, pixel decoders and transformer decoders that, while effective,  introduce significant architectural complexity. To simplify this, EoMT~\citep{kerssies2025eomt} successfully folded learnable instance queries directly into the ViT image backbone. Similar to VidEoMT~\citep{norouzi2026videomt}, we apply this approach to dynamic videos, but unlike their approach, we do not need the additional query propagation and fusion modules they introduced.

\para{Unified reconstruction and recognition.} 
Several prior methods to unify reconstruction and recognition were built upon implicit representations such as NeRF~\citep{mildenhall2021nerf} or Gaussian Splats~\citep{kerbl2023gaussiansplat}. Examples are Panoptic Lifting~\citep{siddiqui2023panoptic}, Panoptic NeRF~\citep{fu2022panoptic}, DFF-NeRF~\citep{Kobayashi2022DecomposingNF}, and Feature 3DGS~\citep{zhou2024feature}. More recent work adds semantics to FRMs: UNITE~\citep{koch2025unite} and IGGT~\citep{li_iggt:_2025} add instance embeddings trained with a contrastive loss which requires clustering to get the instances. UNITE additionally trains a semantic prediction head while IGGT relies on OpenSeg~\citep{ghiasi2022openseg}. PanSt3R~\cite{zust2025panst3r} and Pano3D~\cite{barberteguy2026pano3d} instead attach a Mask2Former-like~\citep{cheng2022masked} prediction head. All these works build upon models trained for static scenes based on the dense prediction paradigm. Instead, we build on sparse pointwise queries which were designed for dynamic scenes and create a compatible object query mechanism.

\section{Method}\label{sec:method}

\begin{figure*}[t]
\vspace{-0.7cm} 
\includegraphics[width=\linewidth]{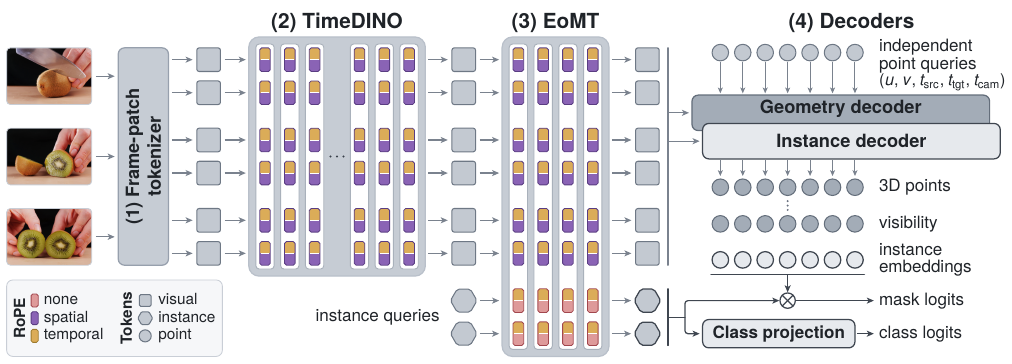}
\vspace{-0.4cm}
\caption{\textbf{Overview of \arrow}. 
Given a dynamic video of any length, we first tokenize spatial frame patches. We process them with TimeDINO which transforms DINOv3 into a video model with temporal RoPE and global attention layers (\cref{sec:primer}). We integrate instance queries into the backbone (EoMT, \cref{sec:eomt}) and use their output tokens to predict class embeddings (\cref{sec:decoder}). Our input queries specify a source location in the video, a target timestamp, and target camera viewpoint. We anchor them in time through projected mean frame embeddings, process them with a geometry-specific decoder with task-specific heads and a segmentation decoder which produces instance embeddings. Instance embeddings are used for inner-product mask segmentation (\cref{sec:decoder}).}
\label{fig:overview}
\end{figure*}

We propose \arrow, a unified model for feed-forward 4D reconstruction, tracking, and semantic and instance segmentation.
\arrow uses a powerful encoder followed by two efficient point-wise decoders.
As shown in \Cref{fig:overview}, input videos of arbitrary length are first processed globally via our modified \emph{TimeDINO} encoder, resulting in a dense scene representation.
A number of instance queries then interact with the TimeDINO features in an \emph{Encoder-only Mask Transformer} module (EoMT, \cite{kerssies2025eomt}).
The resulting scene representation can finally be queried at arbitrary points for their 3D position, motion, and instance assignments across the scene via the efficient cross-attention decoders which share the same architecture.

\subsection{Variable-length Video Encoder}\label{sec:primer}

Given an arbitrary-length video $\tV \in \R^{T \times H \times W \times 3}$ of $T$ ordered frames accompanied by timestamps $\vtau = (\tau_1, \tau_2, \dots, \tau_T) \in \R^T$, our objective is to jointly predict dense metric 3D point trajectories, point visibility states, camera poses, and instance-level semantic masks within a single forward pass.
We upgrade the image-pretrained DINOv3 encoder~\citep{simeoni2025dinov3} to time-aware 4D video using temporal RoPE~\citep{Su2021RoFormer_rope} encodings, dubbed \emph{TimeDINO}. 
Our choice is based on the fact that DINOv3
(i) has been shown to be well-suited for segmentation,
(ii) natively uses 2D spatial RoPE, suggesting a natural extension to the time axis,
(iii) has been pre-trained with register tokens $\mZ_t^{\text{reg}} \in \R^{4 \times D}$.
Intuitively, networks trained with non-visual tokens facilitate the addition of extra task-specific (non-visual) tokens into the sequence without destabilizing self-attention or degrading visual features.

After extracting patch embeddings, we prepend structured prefix tokens to the $N$ spatial patch tokens of each frame $t \in \{1, \dots, T\}$:
\begin{equation}
\mZ_t = \Big[ \mZ_t^{\text{meta}}, \; \mZ_t^{\text{extra}}, \; \mZ_t^{\text{reg}}, \; \mZ_t^{\text{patch}} \Big] ,
\end{equation}
where $\mZ_t \in \R^{(N_{\text{prefix}} + N) \times D}$.
Specifically, $N_{\text{prefix}} = 7$, comprising $\mZ_t^{\text{meta}}$ which projects the image aspect ratio and known camera metadata, two learnable extra tokens $\mZ_t^{\text{extra}}$, and the four register tokens $\mZ_t^{\text{reg}}$.
The extra tokens are temporally mean-pooled at the output of the final backbone layer and 
used to predict scene scale and focal length.
All prefix and register tokens remain unrotated by spatial RoPE to preserve coordinate invariance, but are affected by the temporal RoPE introduced below.

To repurpose DINOv3 to video we input \emph{all} tokens of \emph{all} frames, resulting in a model which has only global attention layers (in contrast to e.g.~\cite{arnab2021vivit,bertasius2021timesformer} who use alternating frame-based and global attention). 
More importantly, we make it time-aware by inserting \emph{temporal} RoPE into the backbone. 
This mechanism allows us to directly inject continuous time-delta information into the encoder without needing to anchor the time axis to any particular frame. This is a critical design choice to enable efficient random frame sub-sampling during training because it allows us to feed clips of a different duration without needing to change the number of input frames (see \Cref{sec:traininghellotest}). At inference time this explicit time representation extrapolates across variable frame counts.
Specifically, we use a factorized RoPE formulation where half of the channels are used for spatial RoPE and the other half are repurposed for temporal RoPE (originally DINOv3 uses spatial RoPE for all channels). Finally, instead of using RoPE directly we use its generalized version STRING~\cite{schenck2025string} which enables us to also finetune RoPE frequencies.

\subsection{4D Object Instance Tokens}\label{sec:eomt}
Standard video instance segmentation pipelines rely on heavy auxiliary decoders such as multi-scale deformable attention pixel decoders~\citep{cheng2022masked} or dedicated mask transformers. In \arrow, we eliminate separate segmentation decoders by extending the Encoder-only Mask Transformer (EoMT)~\citep{kerssies2025eomt} paradigm into dynamic 4D video.

Specifically, we instantiate $K$ learnable instance queries
$\mQ^{\text{obj}}_{0} \in \R^{K \times D}$
and inject them as prefix tokens for all frames just before the last $L_{\text{tail}}=4$ layers. This yields:
\begin{equation}
\mZ_{t}^{\text{tail}} = \Big[ \mQ^{\text{obj}}_t, \mZ_t^{\text{meta}}, \; \mZ_t^{\text{extra}}, \; \mZ_t^{\text{reg}}, \; \mZ_t^{\text{patch}} \Big] ,
\end{equation}
where $\mZ_{t}^{\text{tail}} \in \R^{(K + N_{\text{prefix}} + N) \times D}$, and instance queries are the same for each frame and are treated as prefix tokens receiving temporal but not spatial RoPE.
Across the final $L_{\text{tail}}$ global layers, standard self-attention yields object-query-to-patch, patch-to-patch, and object-query-to-object-query attention.
At the output of the final encoder layer, the sequence is split into the refined spatial scene features $\tF \in \R^{T \times N \times D}$ while the refined instance queries are mean-pooled across frames resulting in $\mQ_{\text{obj}} \in \R^{K \times D}$.

\subsection{Content-Aware Pointwise Decoding}\label{sec:decoder}

In pointwise decoding, each query must specify an \emph{exact} spatio-temporal location: a continuous 2D coordinate $(u, v)$ on source frame $t_{\text{src}}$, tracked to its 3D state at target timestamp $t_{\text{tgt}}$, and evaluated from the camera viewpoint of $t_{\text{cam}}$. 
While continuous 2D Fourier embeddings generalize spatial coordinates $(u, v)$ seamlessly across all frames, anchoring the three temporal locations ($t_{\text{src}}, t_{\text{tgt}}, t_{\text{cam}}$) is fundamentally challenging under variable-length sequences.
For this reason, D4RT retrieves temporal embeddings from learned lookup tables $\mE[t]$, permanently locking inference to the exact frame count observed during training.

To overcome this limitation, we propose \emph{Content-Aware Frame Pooling}.
Instead of static indices that fail to generalize, we anchor temporal locations directly in the scene content of each frame. 
Specifically, we compute a content summary vector for each frame $t$ by spatially mean-pooling its refined output patch tokens from the backbone features $\tF$ into $\bar{\vf}$.
We then dynamically generate continuous time embeddings through learned linear projections of these content-aware vectors:
$\ve_{t_{\text{src}}}\,{=}\,\mW_{\text{src}} \bar{\vf}_{t_{\text{src}}}$,
$\ve_{t_{\text{tgt}}}\,{=}\,\mW_{\text{tgt}} \bar{\vf}_{t_{\text{tgt}}}$,
$\ve_{t_{\text{cam}}}\,{=}\,\mW_{\text{cam}} \bar{\vf}_{t_{\text{cam}}}$,
for learned projection matrices $\mW_{\text{src}}, \mW_{\text{tgt}}, \mW_{\text{cam}} \in \R^{D \times D}$.

For any point query $\vq = (u, v, t_{\text{src}}, t_{\text{tgt}}, t_{\text{cam}})$, the input query token $\vz_{\vq} \in \R^D$ is assembled as

\begin{equation}
\begin{aligned}
\vz_{\vq} = \operatorname{FourierEmbed}(u, v) + \ve_{t_{\text{src}}} + \ve_{t_{\text{tgt}}} + \ve_{t_{\text{cam}}} \\
+ \operatorname{MLP}\left(\operatorname{BilinearPatch}_{9 \times 9}(u, v, t_{\text{src}})\right),
\label{eq:d4rt_query}
\end{aligned}
\end{equation}

in which D4RT's static lookup tables are replaced by our content-aware embeddings $\ve_{t_{\text{src}}}, \ve_{t_{\text{tgt}}}, \ve_{t_{\text{cam}}}$,  $\operatorname{FourierEmbed}(u, v)$ encodes continuous 2D position, and the $9 \times 9$ bilinear patch provides high-frequency local appearance conditioning. 
The resulting query representation is fully content-aware across both space and time, generalizing gracefully to arbitrary sequence lengths $T$ at inference.

The query tokens $\vz_{\vq}$ pass through two 8-layer cross-attention decoders, one for geometry and one for instance segmentation. The geometry predictions are obtained, like in the original D4RT, using lightweight linear heads on top of the decoded geometry representation. The instance embedding $\ve_i$  for every query $i$ is obtained with an MLP head on top of the decoded instance representation.
To predict the mask logit $m_i$ we take the inner product with projected instance queries. 
For semantic category classification, we apply normalized CLIP~\citep{radford2021learning} embeddings $\mT_{\text{cls}} \in \R^{C \times D_{\text{text}}}$ and predict class logits $\vc_i$ for all $C$ classes. More formally this results in:

\noindent
\begin{minipage}{0.48\textwidth}
  \begin{equation}
    m_i = \big\langle \mW_{\text{mask}} \mQ_{\text{obj}},\, \ve_i \big\rangle
    \label{eq:mask_logit}
  \end{equation}
\end{minipage}\hfill
\begin{minipage}{0.48\textwidth}
  \begin{equation}
    \vc_i = \big\langle \mW_{\text{cls}} \mQ_{\text{obj}},\, \mT_{\text{cls}} \big\rangle
    \label{eq:cls_logit}
  \end{equation}
\end{minipage}

Using CLIP embeddings makes it straightforward to combine datasets with different category sets during training and evaluation. Following D4RT we also predict a normalized 3D point position, 2D image coordinate, 3D surface normal, target point visibility, point motion, and a confidence weight
for each query.

\begin{table*}[!t]
 \vspace{-.7cm}
  \centering
  \caption{\textbf{Video Instance Segmentation, 3D Tracking, and 4D Point Cloud Reconstruction.} \arrow has the best results on 3D tracking while being competitive on Video Instance Segmentation and 4D point cloud reconstruction. $^*$For a fairer comparison, we fed 384 resolution videos to SAM3. $^\dagger$ LOMM and DVIS++ use a different set of weights for each dataset.}
  \label{tab:unified_benchmarks}
  \small
  \begin{tabular*}{\textwidth}{@{\extracolsep{\fill}} l ccc c cc}
    \toprule
    & \multicolumn{3}{c}{\textbf{Video Instance Seg.}}
    & \multicolumn{1}{c}{\textbf{3D Tracking}}
    & \multicolumn{2}{c}{\textbf{4D Point Cloud}} \\
    \cmidrule(lr){2-4} \cmidrule(lr){5-5} \cmidrule(lr){6-7}
    & \textbf{OVIS} & \textbf{YTVIS'19} & \textbf{YTVIS'21}
    & \textbf{TAPVid-3D}
    & \textbf{Sintel} & \textbf{ScanNet} \\
    \textbf{Method} & AP $\uparrow$ & AP $\uparrow$ & AP $\uparrow$
    & AJ $\uparrow$
    & $L_1 \downarrow$ & $L_1 \downarrow$ \\
    \midrule
    \rowcolor{gray!15}
    \multicolumn{7}{@{}l}{\textbf{3D/4D Reconstruction \& Tracking}} \\
    MegaSaM~\cite{li2025megasam}          & --   & --   & --   & --    & 1.531 & 0.072 \\
    VGGT~\cite{wang2025vggt}             & --   & --   & --   & --    & 1.582 & 0.063 \\
    VGGT-$\Omega$~\cite{wang2026vggt_omega}    & --   & --   & --   & --    & 1.139 & 0.037 \\
    MapAnything~\cite{keetha2025mapanything}      & --   & --   & --   & --    & 1.718 & 0.064 \\
    $\pi^3$~\cite{wang2025pi3}          & --   & --   & --   & --    & 1.139 & 0.030 \\
    SpatialTrackerV2~\cite{xiao2025spatialtrackerv2} & --   & --   & --   & 0.140 & 1.375 & 0.036 \\ %
    D4RT~\cite{zhang2026d4rt}             & --   & --   & --   & 0.212 & 0.768 & 0.028 \\ %
    \midrule
    \rowcolor{gray!15}
    \multicolumn{7}{@{}l}{\textbf{2D Video Instance Segmentation}} \\
    DVIS++~\cite{zhang2025dvis++}                     & 53.4\rlap{$^\dagger$} & 68.3\rlap{$^\dagger$} & 63.9\rlap{$^\dagger$} & --    & --    & --    \\
    LOMM~\cite{lee2025lomm}                       & 51.7\rlap{$^\dagger$} & 70.1\rlap{$^\dagger$} & 66.2\rlap{$^\dagger$} & --    & --    & --    \\
    SAM3$^*$~\cite{carion2026sam3}         & 58.1 & 55.7 & 55.1 & --    & --    & --    \\
    \midrule
    \rowcolor{gray!15}
    \multicolumn{7}{@{}l}{\textbf{Unified Video Instance Segmentation + 3D/4D Reconstruction \& Tracking}} \\
    \arrow (Ours)           & 57.5 & 66.0 & 62.3 & 0.225 & 0.962 & 0.026 \\ %
    \bottomrule
  \end{tabular*}
\end{table*}

\subsection{Training}\label{sec:losses}
\label{sec:traininghellotest}

We train \arrow in three stages. First we train a model following the original D4RT recipe but with the TimeDINO backbone: 500k steps, batch size 64, resolution 256. Then we train for an additional 100k steps at resolution 384. Starting from these weights, we add the segmentation-specific components and train \arrow end-to-end for another 100k steps. This three-stage setup enables rapid iterations. For the last stage we use a joint multi-task objective which combines both instance recognition and D4RT's geometric supervision:
\begin{equation}
\Ls = \lambda_{\text{inst}} \Ls_{\text{inst}} + \lambda_{\text{inst\_embed}} \Ls_{\text{inst\_embed}} + \frac{1}{Q} \sum_{i=1}^{Q} \Ls^{(i)}_{\text{geom}},
\label{eq:total_loss}
\end{equation}
where each query point $i$ is supervised by the confidence-weighted geometric loss from D4RT:
\begin{equation}
\begin{aligned}
\Ls^{(i)}_{\text{geom}} = \; & \gamma_i \, \lambda_{\text{3D}} \Ls^{(i)}_{\text{3D}} - \lambda_{\text{conf}} \log \gamma_i + \lambda_{\text{2D}} \Ls^{(i)}_{\text{2D}} \\
& + \lambda_{\text{vis}} \Ls^{(i)}_{\text{vis}} + \lambda_{\text{displ}} \Ls^{(i)}_{\text{displ}} + \lambda_{\text{normal}} \Ls^{(i)}_{\text{normal}},
\end{aligned}
\label{eq:geom_loss}
\end{equation}
with predicted confidence $\gamma_i > 0$~\citep{kendall2017uncertainties}.

For segmentation and classification we follow Mask2Former~\citep{cheng2022masked} and compute an optimal bipartite assignment between predicted instance queries and ground-truth instances using the Hungarian algorithm based on mask and category similarity. The instance segmentation loss (weighted by $\lambda_{\text{inst}} = 0.3$) is defined as:
\begin{equation}
\begin{aligned}
\Ls_{\text{inst}} = \; & \lambda_{\text{focal}} \Ls_{\text{focal}}(\mM, \mM^*) + \lambda_{\text{dice}} \Ls_{\text{dice}}(\mM, \mM^*) \\ 
& + \lambda_{\text{cls}} \Ls_{\text{cls}}(\mS, \vy^*),
\end{aligned}
\end{equation}
where $\mM^* \in \{0, 1\}^{K \times Q}$ denotes the Hungarian-assigned ground-truth point-instance masks, $\vy^* \in \{1, \dots, C\}^K$ denotes the ground-truth category labels, $\Ls_{\text{focal}}$ is the point-level sigmoid focal loss~\citep{lin2017focal} ($\lambda_{\text{focal}} = 1.0$), $\Ls_{\text{dice}}$ is the scale-invariant Dice loss ($\lambda_{\text{dice}} = 1.0$), and $\Ls_{\text{cls}}$ is category cross-entropy ($\lambda_{\text{cls}} = 1.0$).
In addition, we found it useful to apply a contrastive loss $\mathcal{L}_{\text{inst\_embed}}$ on the learned instance embeddings $e_i$ using binary NCE~\citep{gutmann2010binaryNCE}.

To preserve the geometric capabilities well, we lowered the learning rates of the pretrained encoder and geometry decoder by a factor 2 and used a small L2 loss (weight 0.002) between its original parameters before co-training on VIS and the updated parameters.

\section{Results}
\label{sec:results}

As there are no established benchmarks for 4D reconstruction and recognition on dynamic scenes, we first evaluate video instance segmentation and reconstruction separately in \cref{sec:results_vis}. On combined geometry and semantic prediction we compare to related work on the static ScanNet++ dataset in \cref{sec:scannet} and finally establish a baseline on the dynamic Waymo dataset in \cref{sec:waymo}.

\emph{Implementation Details.}
All experiments use a ViT-H+/16 TimeDINO encoder and 8-layer decoders.
We train on video clips of 24 frames at a resolution of $384\times384$. To be robust to time variations we sample these clips from $\approx 16$s intervals, keeping the original timestamps. For synthetic static datasets there are no true timestamps, but we assume a virtual 24 fps. Additionally, during preprocessing we randomly scale fps by a factor $0.5$--$2\times$.

\definecolor{arrowRobotsWalkingOnMarsobj36}{RGB}{0,136,255}
\definecolor{arrowRobotsWalkingOnMarsobj39}{RGB}{255,32,32}
\definecolor{arrowRobotsWalkingOnMarsobj42}{RGB}{0,220,64}
\definecolor{arrowHelicopterobj25}{RGB}{0,220,64}
\definecolor{arrowHelicopterobj42}{RGB}{255,32,32}
\definecolor{arrowHelicopterobj55}{RGB}{0,136,255}
\ifdefined\qualW\else\newlength{\qualW}\fi
\ifdefined\qualHalfW\else\newlength{\qualHalfW}\fi
\ifdefined\qualTrackH\else\newlength{\qualTrackH}\fi
\ifdefined\qualTrackBoxL\else\newsavebox{\qualTrackBoxL}\fi
\ifdefined\qualTrackBoxR\else\newsavebox{\qualTrackBoxR}\fi
\providecommand{\qualTrack}[2]{{\setlength{\fboxsep}{0pt}\setlength{\fboxrule}{1.2pt}%
  \fcolorbox{#1}{white}{\includegraphics[height=\dimexpr\qualW-2.4pt\relax]{#2}}}\hspace{0.4em}}
\providecommand{\qualObj}[2]{{\setlength{\fboxsep}{0pt}\setlength{\fboxrule}{1.2pt}%
  \fcolorbox{#1}{white}{\includegraphics[width=\dimexpr\qualW-2.4pt\relax]{#2}}}\hspace{0.4em}}

\providecommand{\qualFrame}[1]{\includegraphics[width=\qualW,height=0.5625\qualW]{#1}}

\begin{figure*}[t]
  \vspace{-0.7cm}
  \centering
  \setlength{\qualHalfW}{0.485\linewidth}%
  \setlength{\qualW}{\dimexpr(\qualHalfW-0.2em)/3\relax}%
  \sbox{\qualTrackBoxL}{%
    \qualTrack{arrowRobotsWalkingOnMarsobj36}{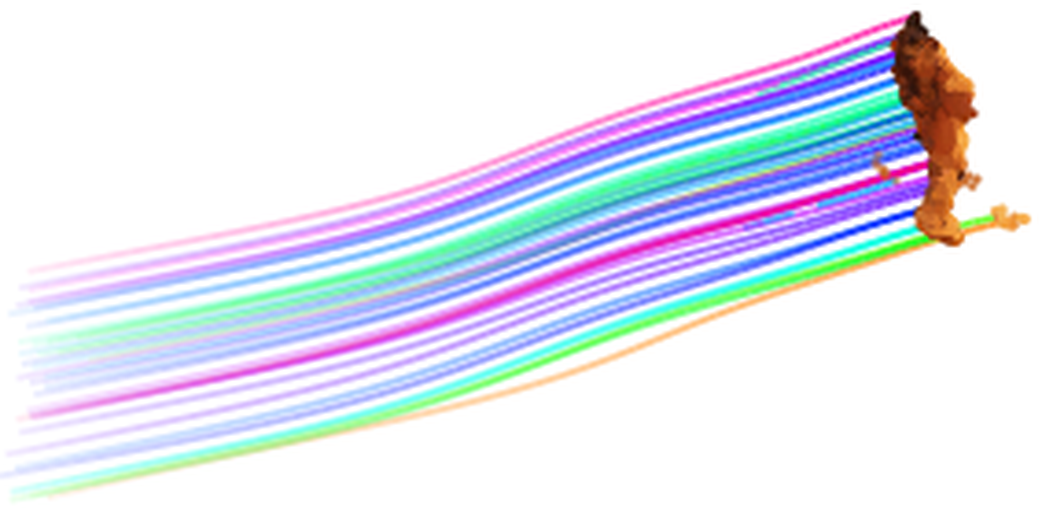}%
    \qualTrack{arrowRobotsWalkingOnMarsobj39}{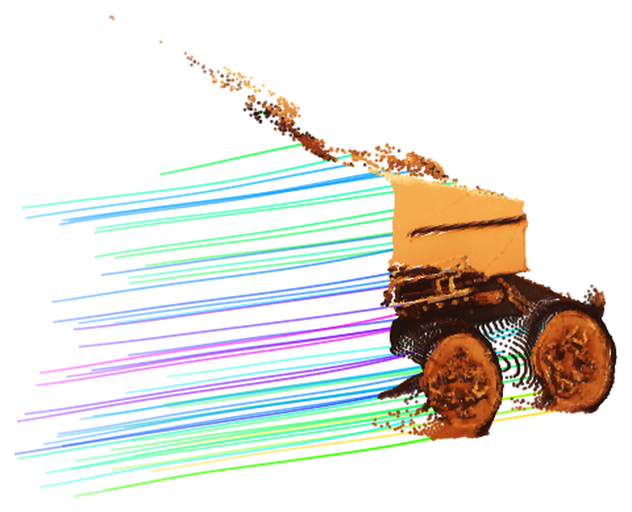}%
    \qualTrack{arrowRobotsWalkingOnMarsobj42}{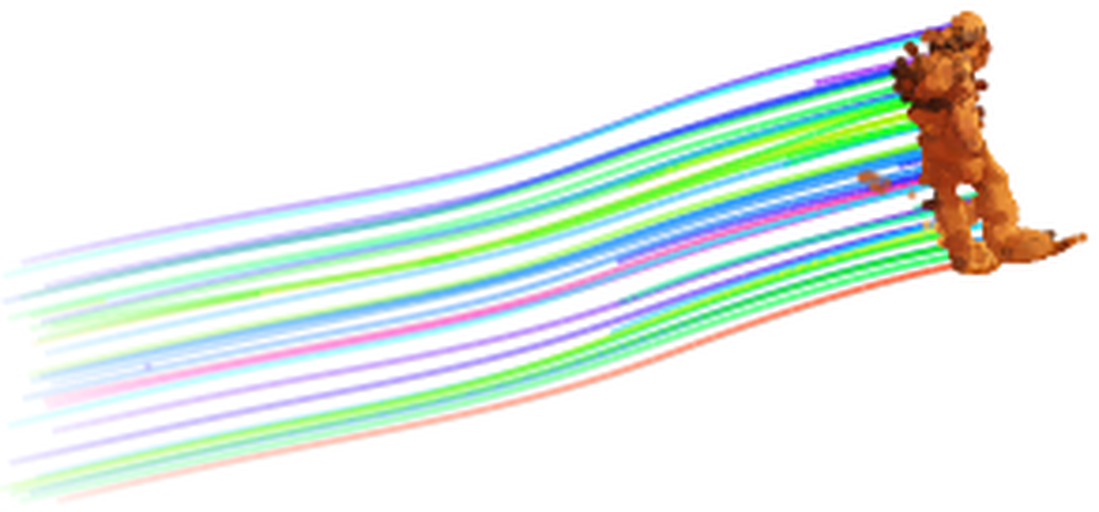}%
    \unskip
  }%
  \sbox{\qualTrackBoxR}{%
    \qualTrack{arrowHelicopterobj25}{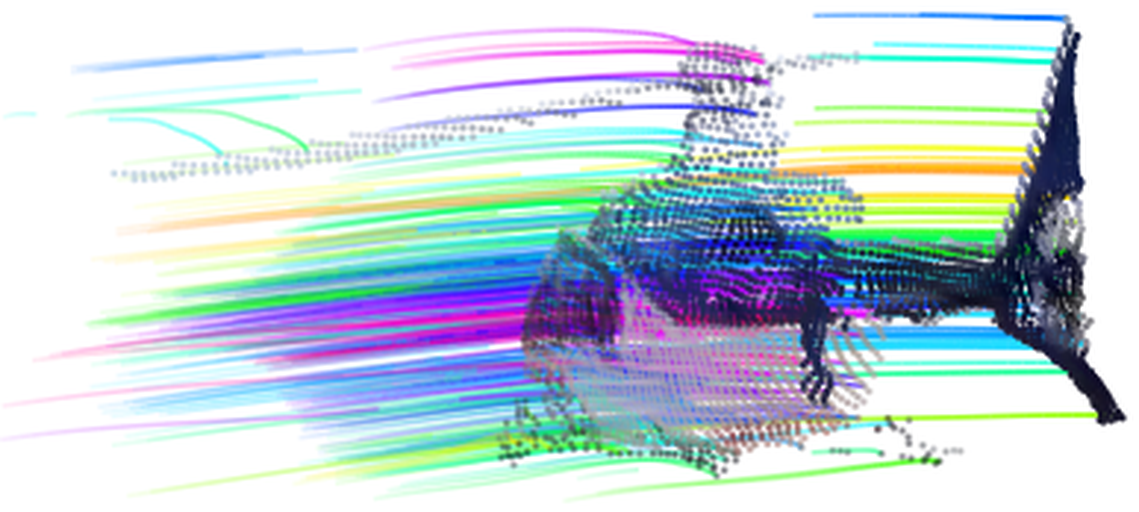}%
    \qualTrack{arrowHelicopterobj42}{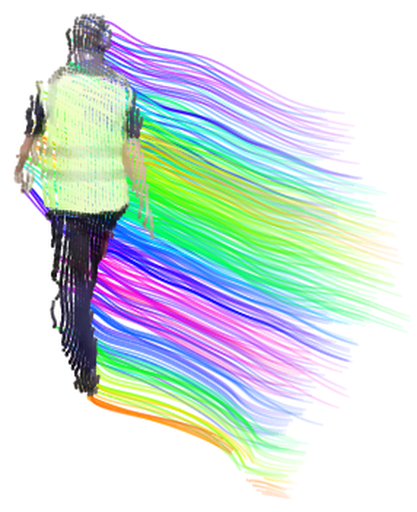}%
    \unskip
  }%
  \setlength{\qualTrackH}{\dimexpr(\ht\qualTrackBoxL+\dp\qualTrackBoxL)*\qualHalfW/\wd\qualTrackBoxL\relax}%
  \ifdim\dimexpr(\ht\qualTrackBoxR+\dp\qualTrackBoxR)*\qualHalfW/\wd\qualTrackBoxR\relax<\qualTrackH
    \setlength{\qualTrackH}{\dimexpr(\ht\qualTrackBoxR+\dp\qualTrackBoxR)*\qualHalfW/\wd\qualTrackBoxR\relax}%
  \fi
  \makebox[\linewidth][c]{%
    \begin{minipage}[t]{\qualHalfW}\centering
      \makebox[\linewidth][c]{%
        \qualFrame{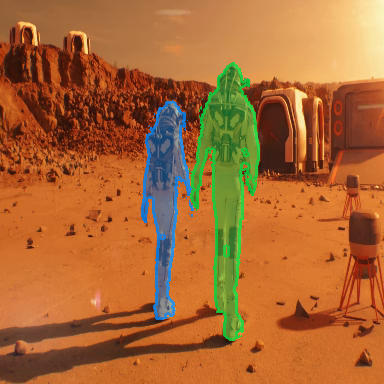}\hspace{0.1em}%
        \qualFrame{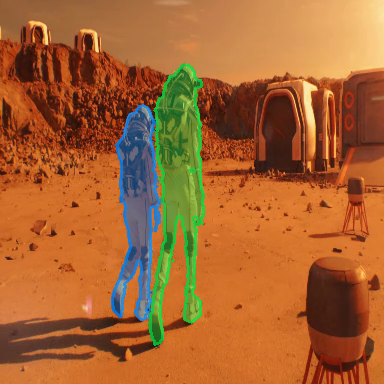}\hspace{0.1em}%
        \qualFrame{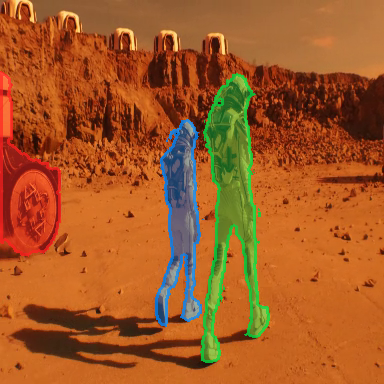}%
      }\\[0.1em]
      \makebox[\linewidth][c]{%
        \qualFrame{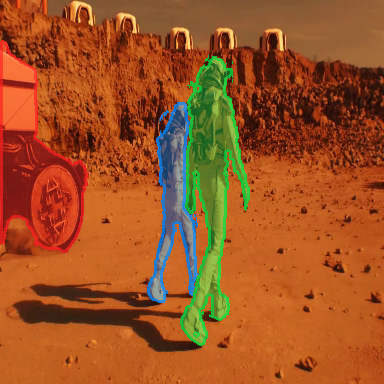}\hspace{0.1em}%
        \qualFrame{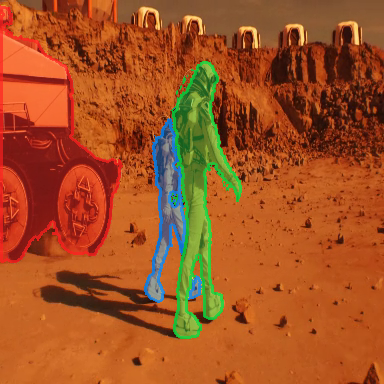}\hspace{0.1em}%
        \qualFrame{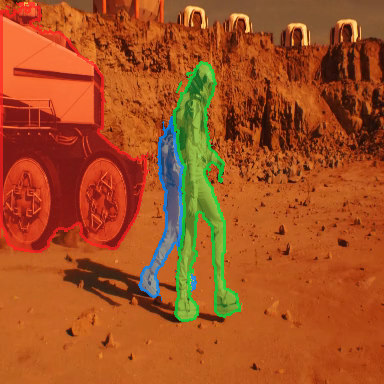}%
      }\\[0.2em]
      \makebox[\linewidth][c]{\resizebox*{!}{\qualTrackH}{\usebox{\qualTrackBoxL}}}%
    \end{minipage}%
    \hfill\hfill
    \begin{minipage}[t]{\qualHalfW}\centering
      \makebox[\linewidth][c]{%
        \qualFrame{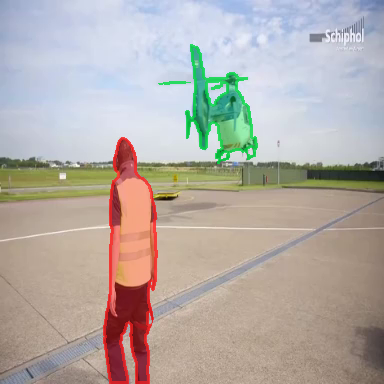}\hspace{0.1em}%
        \qualFrame{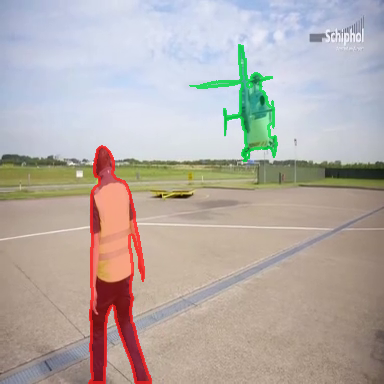}\hspace{0.1em}%
        \qualFrame{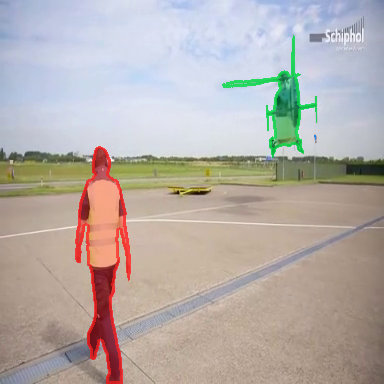}%
      }\\[0.1em]
      \makebox[\linewidth][c]{%
        \qualFrame{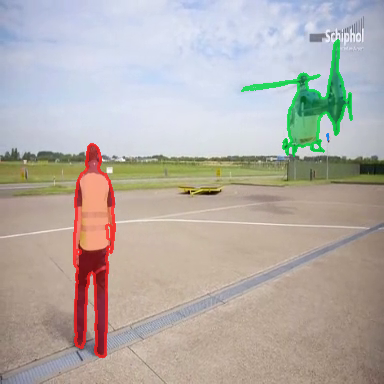}\hspace{0.1em}%
        \qualFrame{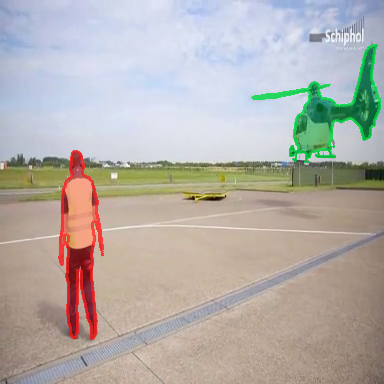}\hspace{0.1em}%
        \qualFrame{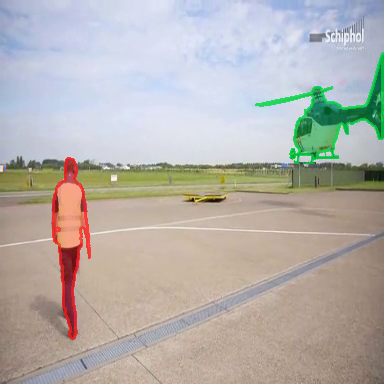}%
      }\\[0.2em]
      \makebox[\linewidth][c]{\resizebox*{!}{\qualTrackH}{\usebox{\qualTrackBoxR}}}%
    \end{minipage}%
  }
  \vspace{-0.0cm}
    \caption{\textbf{Extracting how each object moves in 3D}, shown for two videos (left and right). Top two rows: six uniformly sampled frames with the instance masks predicted by \arrow. Bottom row: 3D point map of each object at the last frame, with its 3D point tracks. Outline colors match the instance masks. See \cref{sec:results_vis} for details.}   
  \label{fig:qual_obj_motion}
\end{figure*}

\subsection{Video Instance Segmentation and 3D/4D Reconstruction}
\label{sec:results_vis}

Video instance segmentation (VIS) requires jointly detecting, segmenting, and tracking instances through time in dynamic videos. 
At the same time, we also want strong 4D tracking and reconstruction performance. Therefore we co-train \arrow on the 3D/4D dataset mixture of D4RT
alongside the VIS datasets YTVIS'19~\citep{yang2019vis}, YTVIS'21~\citep{vis2021}, and OVIS~\citep{qi2022ovis}. Additionally we train on COCO~\citep{lin2014microsoft_coco} images which we turn into ’videos’ by cropping and panning images following a smooth trajectory.  
For each dataset we use its specific vocabulary represented by their text embeddings of their labels. %
We use $K\,{=}\,64$ instance queries. During inference we process each video in a single forward pass at its native frame count (max 292 frames).
On VIS we report standard Average Precision (AP) while for geometry we measure depth prediction in Absolute Relative Error (AbsRel)~\citep{AbsRelErr} and point cloud prediction as mean L1 distance.
See results in \cref{tab:unified_benchmarks}.

Remarkably, \arrow outperforms the highly specialized and complex VIS models LOMM and DVIS++ on the challenging occlusion-heavy benchmark OVIS by $+5.8$~AP and $+4.1$~AP respectively.
On YTVIS'19 and YTVIS'21 our results are still strong, even though LOMM and DVIS++ use a different specialized set of weights to obtain results for each dataset and can finetune to the specific data distribution and vocabulary. When we feed SAM3~\cite{carion2026sam3} 384 videos, it has a slightly better performance on OVIS which has many small instances. We do note that SAM3 internally still upsamples to 1008 resolution which results in almost $9\times$ more visual tokens per frame than 4RROW. We outperform SAM3 on YTVIS'19 and '21.
In terms of 3D tracking, 4RROW is slightly better than D4RT (0.225 AJ vs 0.212 AJ on TAPVid-3D) and SOTA. For 4D point cloud reconstruction results are SOTA for ScanNet. Yet on Sintel, D4RT is the only method which yields better results.
Overall, the results demonstrate that a single feedforward model can unify strong Video Instance Segmentation with
competitive 3D/4D reconstruction.

\paragraph{Qualitative results.} 
To demonstrate the joint tracking and instance segmentation capabilities of our model, we apply \arrow to in-the-wild videos and show qualitative results in \Cref{fig:qual_obj_motion} and in our interactive supplementary material.
From a single forward pass, \arrow segments and tracks each object instance through the video and lifts it to 3D, which makes it possible to extract how each object moves in 3D. For each object, we take its 3D point map at the last frame and query these points across all frames. This gives 4D point tracks in world coordinates.

\definecolor{cmpSprinterd4rtobj01}{RGB}{255,32,32}
\definecolor{cmpSprinteroursobj11}{RGB}{0,220,64}
\definecolor{cmpSprinteroursobj25}{RGB}{255,215,0}
\definecolor{cmpSprinteroursobj33}{RGB}{0,136,255}
\definecolor{cmpSprinteroursobj42}{RGB}{255,32,32}
\definecolor{cmpAppled4rtobj01}{RGB}{255,32,32}
\definecolor{cmpAppleoursobj42}{RGB}{255,32,32}
\ifdefined\cmpW\else\newlength{\cmpW}\fi
\providecommand{\cmpBox}[3]{{\setlength{\fboxsep}{0pt}\setlength{\fboxrule}{1.2pt}%
  \fcolorbox{#1}{white}{\includegraphics[width=\dimexpr#2-2.4pt\relax]{#3}}}}
\begin{figure}[t]
  \vspace{-0.2cm}
  \centering
  \setlength{\cmpW}{0.235\linewidth}
  {\small
  \makebox[\dimexpr2\cmpW+0.3em\relax]{D4RT \citep{zhang2026d4rt}}\hspace{0.7em}%
  \makebox[\dimexpr2\cmpW+0.3em\relax]{\arrow (ours)}}\\[0.1em]
  {\scriptsize
  \makebox[\cmpW]{segmentation}\hspace{0.3em}%
  \makebox[\cmpW]{multiframe reconstruction}\hspace{1.2em}%
  \makebox[\cmpW]{segmentation}\hspace{0.3em}%
  \makebox[\cmpW]{multiframe reconstruction}}\\[0.2em]
  \makebox[\linewidth][c]{%
    \includegraphics[width=\cmpW]{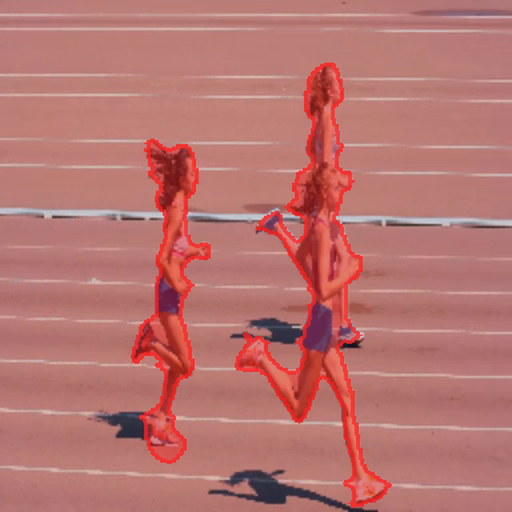}\hspace{0.3em}%
    \cmpBox{cmpSprinterd4rtobj01}{\cmpW}{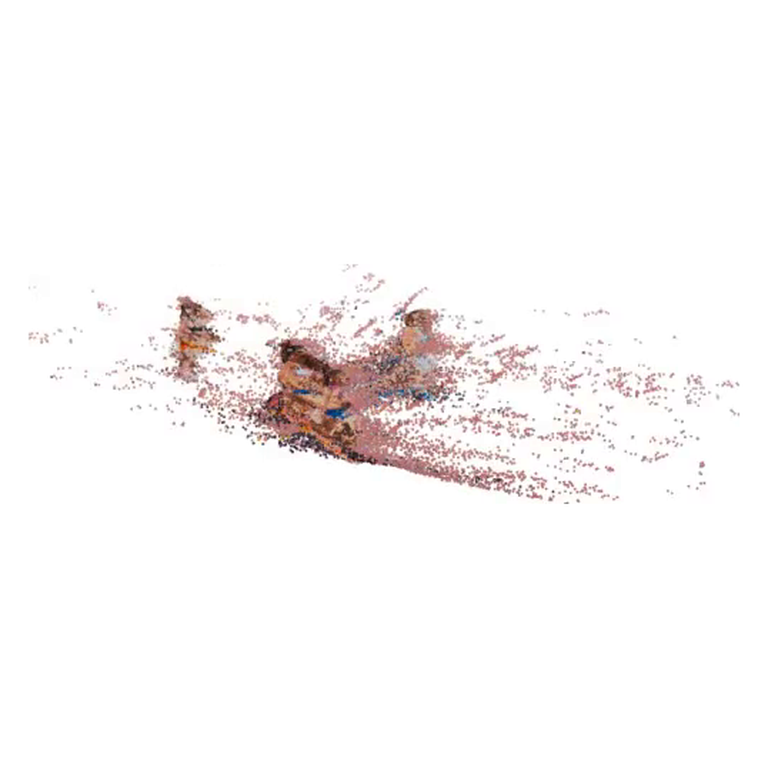}%
    \hspace{1.2em}%
    \includegraphics[width=\cmpW]{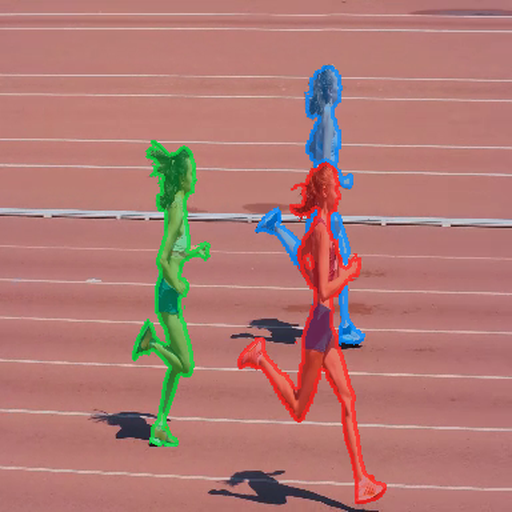}\hspace{0.3em}%
    \begin{minipage}[b]{\cmpW}\centering\lineskip=0.15em
      \cmpBox{cmpSprinteroursobj11}{\dimexpr0.5\cmpW-0.1em\relax}{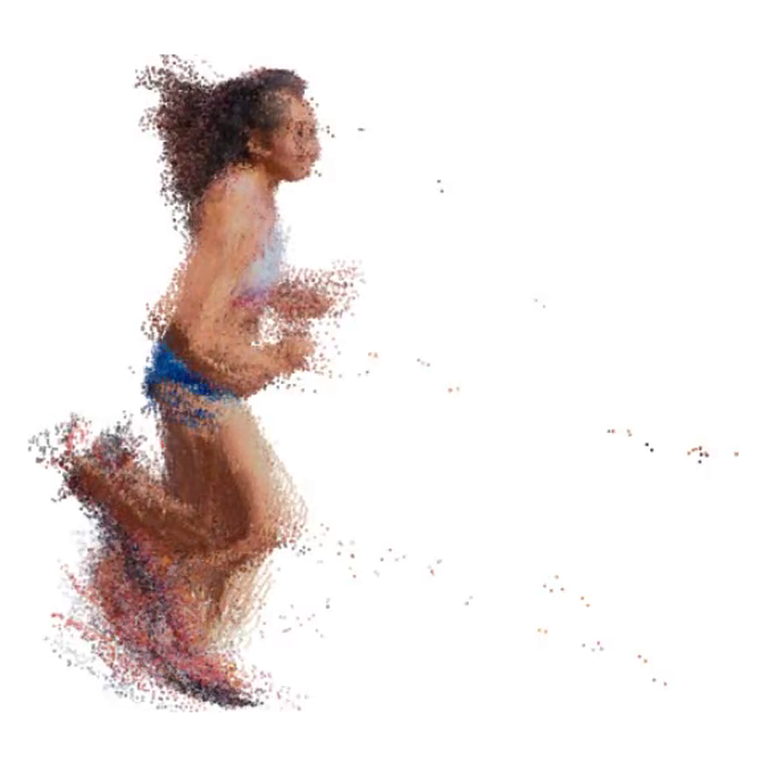}\hspace{0.2em}%
      \cmpBox{cmpSprinteroursobj33}{\dimexpr0.5\cmpW-0.1em\relax}{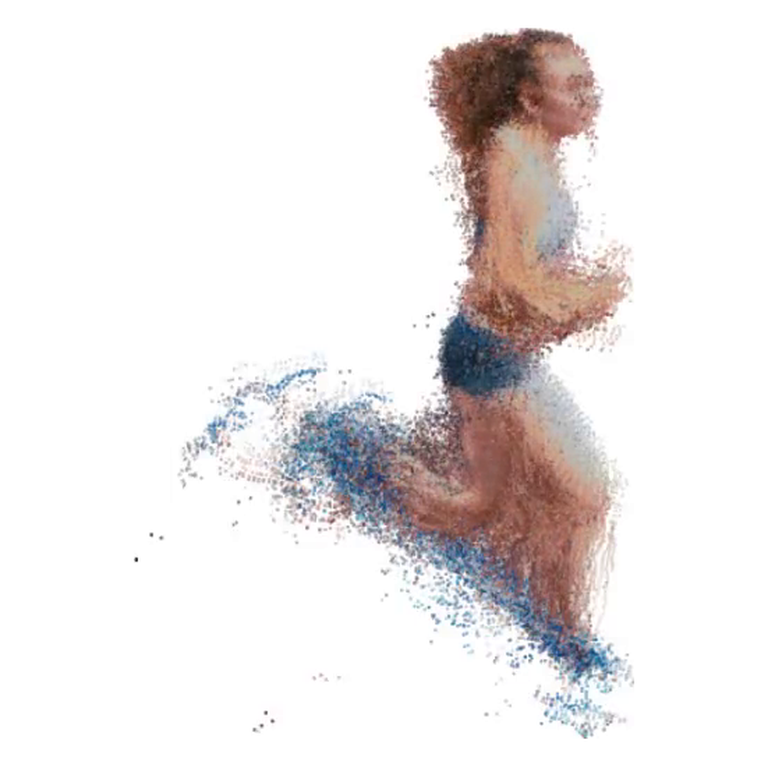}\hspace{0.2em}%
      \cmpBox{cmpSprinteroursobj42}{\dimexpr0.5\cmpW-0.1em\relax}{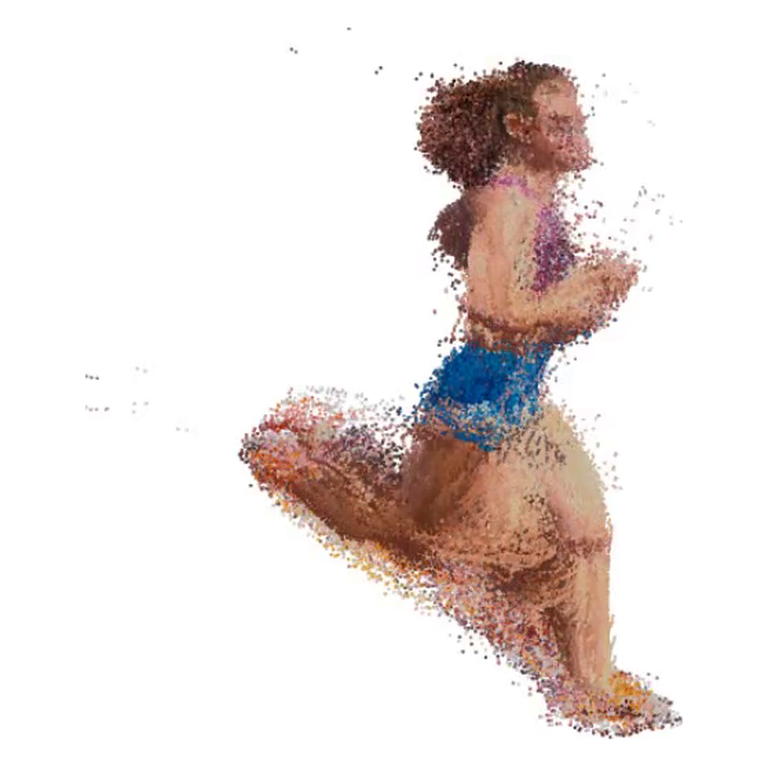}%
    \end{minipage}%
  }\\[0.6em]
  \makebox[\linewidth][c]{%
    \includegraphics[width=\cmpW]{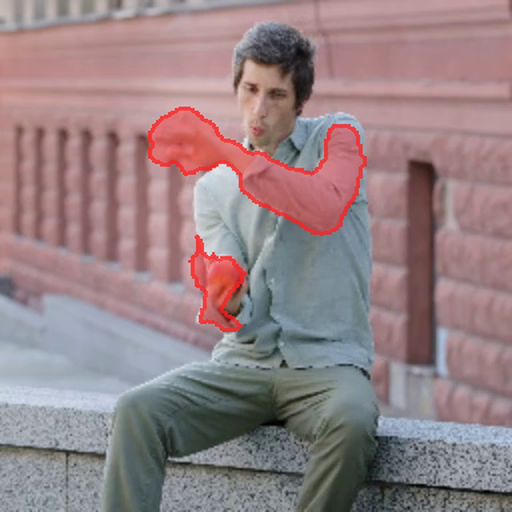}\hspace{0.3em}%
    \cmpBox{cmpAppled4rtobj01}{\cmpW}{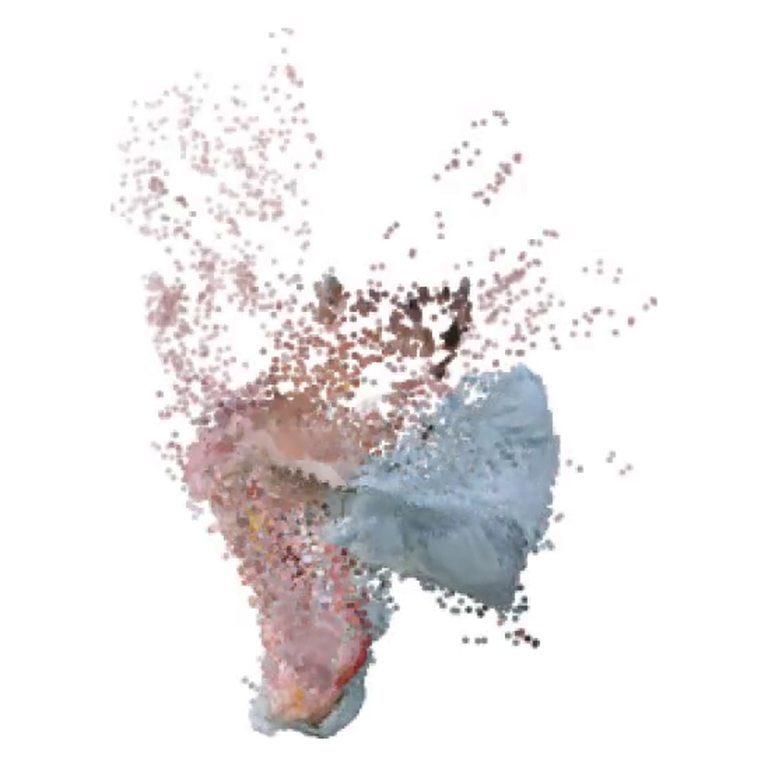}%
    \hspace{1.2em}%
    \includegraphics[width=\cmpW]{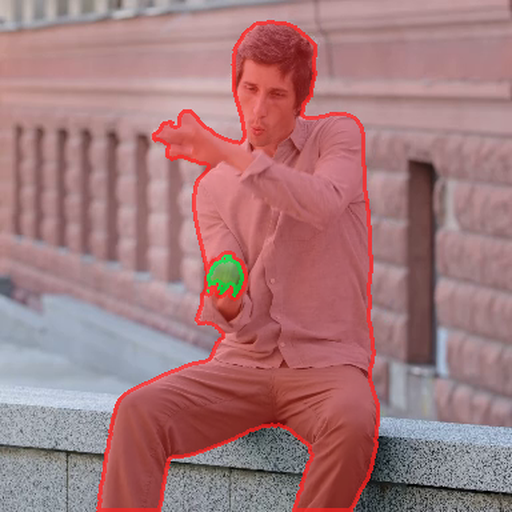}\hspace{0.3em}%
    \cmpBox{cmpAppleoursobj42}{\cmpW}{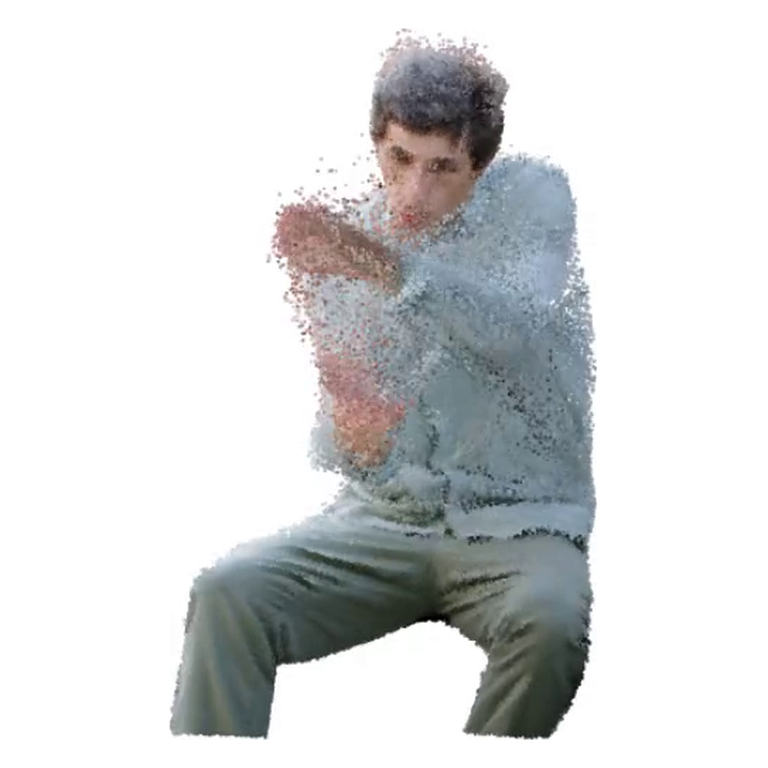}%
  }\\[0.6em]
  \vspace{-0.0cm}
  \caption{\textbf{Multiframe reconstruction of dynamic objects: comparison with D4RT.} For each sequence: object segmentation at the middle frame, and the reconstruction frozen at that time. D4RT segments by motion, while \arrow segments object instances. As can be seen, we can cleanly recover multiframe point clouds for individual instances. See \cref{sec:results_vis} for details.}
\label{fig:qual_cmp_d4rt}
  \vspace{-0.5cm}
\end{figure}

In \cref{fig:qual_cmp_d4rt}, we compare to D4RT on multiframe reconstruction of dynamic objects: points from all frames are tracked into a frozen reference time (the middle frame).
D4RT predicts geometry and tracks, but has no notion of objects. The foreground can therefore only be obtained from motion by thresholding point motion relative to the static background. As a result, background points leak into the reconstruction. Objects that move together are merged into a single region (the sprinters), and static parts of an object are missed (only the moving arms and apple are segmented, and the rest of the person is missing). The resulting frozen-in-time reconstructions therefore mix distinct objects or miss parts of them. By explicitly segmenting object instances, \arrow produces clean masks that separate instances whether or not they move, and obtains a multiframe reconstruction of each object frozen in time. We encourage readers to view the accompanying videos and interactive 3D reconstructions in the supplemental material. We also note that such dynamic tracking capabilities are absent from architectures based on DUSt3R or VGGT. See our supplementary material for more examples.

\subsection{Static dataset: ScanNet++}\label{sec:scannet}
\label{sec:results_scannetpp}

ScanNet++~\citep{yeshwanthliu2023scannetpp} provides high-fidelity indoor scans of static scenes with aligned 3D geometry and dense semantic labels of 100 classes.
We measure combined reconstruction and recognition using 3D mIoU as introduced by IGGT~\citep{li_iggt:_2025}. This voxelizes the 3D space in 10cm cubes and considers a voxel to be a true positive if the model correctly predicts both the spatial occupancy and its class. The mean Intersection-over-Union (mIoU) is first calculated per frame and then averaged over all frames. They also report 2D mIoU averaged per frame. However, because the IGGT paper selected a very small set of 9 scenes spaced widely apart and drawn from the training set, we also evaluate on the full ScanNet++ validation set where we use 48 linearly spaced frames per scene.

For this scenario we train our model only on a static 3D dataset mixture of D4RT plus COCO `videos', Scannet, and ScanNet++, removing the 9 IGGT scenes used as test set from the ScanNet++ training data. Only for COCO, Scannet and ScanNet++ we use the instances and class labels. Results are presented in \cref{tab:scannetpp}.
On the ScanNet++ validation we outperform Pano3D by a significant margin on 3D mIoU: our method yields 31.5 3D mIoU while Pano3D yields 20.6. 
On 2D mIoU results are slightly below Pano3D.

On the 9 IGGT scenes, \arrow significantly outperforms all methods except Pano3D.
We hypothesize that this is because the IGGT scenes consist of only 6--9 frames, spaced widely apart in time. This makes this setting more of a multi-view reconstruction problem than a monocular video and tracking problem for which \arrow is designed: during training we use $\approx$16s clips while the 9 frames of the IGGT scenes are on average spaced 14s apart which is out of distribution and problematic for our temporal RoPE. To test this, we added additional intermediate frames from these scenes such that we do inference on 48 frames. Now when still evaluating on the original 6--9 frames, performance jumps significantly to 34.8\%.

\begin{table}[t]
\vspace{-0.7cm}
\centering
\caption{
\textbf{Combined Reconstruction and Recognition on static ScanNet++ scenes.} \arrow strongly outperforms Pano3D on the validation set and achieves strong performance on IGGT scenes, $^\dagger$which is OOD for 4RROW. Performing inference on 48 frames while evaluating on the original 9 significantly boosts 4RROW performance to 34.8\% 3D mIoU.
}
\label{tab:scannetpp}
\setlength{\tabcolsep}{6pt}
\resizebox{\columnwidth}{!}{%
\begin{tabular}{lcccc}
\toprule
 & \multicolumn{2}{c}{\emph{validation - 48 frames}} & \multicolumn{2}{c}{\emph{9 IGGT train scenes}} \\
\cmidrule(lr){2-3} \cmidrule(lr){4-5}
\bf Method & \bf 3D mIoU & \bf 2D mIoU & \bf 3D mIoU & \bf 2D mIoU \\
\midrule
LSM (multi-view) - \citep{fan2024large_lsm}     & --   & --   & 15.2 & 17.9 \\
Feature-3DGS - \citep{zhou2024feature}          & --   & --   & 10.6 & 22.5 \\
IGGT - \citep{li_iggt:_2025}                    & --   & --   & 20.1 & 31.3 \\
Pano3D (Pi3) - \citep{barberteguy2026pano3d}    & 20.6 & 54.9 & 29.5 & 52.5 \\
\arrow (Ours)                                   & 31.5 & 53.7 & 28.1\rlap{$^\dagger$} & 52.3\rlap{$^\dagger$}\\
\bottomrule
\end{tabular}
}
\end{table}

\subsection{Dynamic Sequences: Waymo}\label{sec:waymo}
\label{sec:results_waymo}

We now provide a baseline for joint semantics and geometry prediction for the Waymo Open dataset~\citep{waymo}. This is a dynamic dataset of autonomous driving sequences pairing continuous video with synchronized LiDAR measurements. 
The training set has 700 videos, each containing four groups of sparsely annotated frames. The validation set has 20 videos with every other frame annotated. In both splits the videos are 200 frames long.
We use front-camera sequences. We discard from the evaluation per-frame masks that occupy less than $0.125\%$ of the image area. We restrict our evaluation to Pedestrian and Car classes, as the other classes, after filtering, contain very few instances.

\paragraph{Depth-aware AP (DAP).}
To measure segmentation and depth together we propose a novel, depth-aware generalization of
the AP metric used for VIS~\citep{yang2019vis}.
In standard AP for video, a
predicted track is a true positive if its spatio-temporal mask IoU with a
ground-truth track is above a threshold. In DAP, we additionally require the overlapping pixels
to agree in depth. The IoU is computed only over pixels with a LiDAR depth
$g_i$. A pixel inside both masks counts toward the intersection only if the
predicted depth $p_i$ is within a factor $1+\theta$ of $g_i$:
\begin{equation}
\begin{gathered}
   \mathrm{IoU}_\theta(d, g) = \frac{|T_\theta|}{|M_d| + |M_g| - |T_\theta|},
  \\
  T_\theta = \Big\{ i \in M_d \cap M_g \;:\;
      \max\!\Big(\tfrac{g_i}{s\,p_i}, \tfrac{s\,p_i}{g_i}\Big) < 1+\theta \Big\},
\end{gathered}
\end{equation}
where $M_d$ and $M_g$ are the predicted and ground-truth masks restricted to
LiDAR pixels and pooled over all frames. $s$ is one scale per video, the median
of $g_i/p_i$, fitted before matching. A pixel with the right mask but the wrong
depth therefore counts as both a false positive and a false negative, just like a
3D point in the wrong place. Matching, IoU thresholds and precision--recall averaging are the
same as in standard AP. Every COCO-style variant therefore carries over directly, \eg\ AP$_{50}$ becomes DAP$_{50}$, AR@100 becomes DAR@100, \etc We set $\theta$ to $25\%$.
Note that because DAP scores each LiDAR ray on its own with a relative depth tolerance, it avoids voxelization and its pitfalls: choosing a voxel size, sparse or single-point voxels, and voxels that mix objects.

\begin{table}[t]
\vspace{-0.7cm}
  \centering
  \caption{
  \textbf{Dynamic Reconstruction and Recognition on Waymo sequences.} \arrow strongly outperforms our adapted static baseline Pano3D \citep{barberteguy2026pano3d} demonstrating the benefit of combining 4D tracking and instance understanding.
  }
  \label{tab:waymo_dap25}
  \setlength{\tabcolsep}{1pt}
  \begin{tabular*}{\linewidth}{@{\extracolsep{\fill}} l cccccc}
    \toprule
    Method & DAP & DAP$_{50}$ & DAP$_{S}$ & DAP$_{M}$ & DAP$_{L}$  & DAR$_{100}$ \\
    \midrule
     Pano3D           &  3.8 & \phantom{0}9.5  & 1.1 & \phantom{0}5.1 & 28.9  & \phantom{0}6.5 \\
     \arrow           &  9.0 &           19.9  & 2.6 &           14.3 & 61.5  &           15.8 \\      %
    \bottomrule
  \end{tabular*}
\end{table}

\paragraph{Baselines and Results.}
Because joint 4D reconstruction and instance segmentation is an open challenge, there are currently no established baselines evaluated on DAP for dynamic driving datasets. To provide a comparison, we adapt Pano3D~\citep{barberteguy2026pano3d} and retrain it directly on the Waymo Open dataset. For \arrow, we initialized from the checkpoint from the VIS setup (\cref{sec:results_vis}) and continue training for another 25k steps adding Waymo data.
As shown in \cref{tab:waymo_dap25}, \arrow significantly outperforms Pano3D across all metrics. While Pano3D provides a strong baseline for joint 3D reconstruction and semantics, it was designed and optimized specifically for static scenes. The performance gap highlights that dynamic sequences require explicitly handling moving objects and temporal persistence, which \arrow achieves through its unified tracking and 4D instance queries.

\subsection{Ablations}

\para{TimeDINO for VIS.} We found TimeDINO was important to improve VIS. In initial experiments we followed D4RT and used the VideoMAEv2 backbone. Since DINOv3 is excellent for segmentation, we tried distilling frozen DINOv3 features and feeding both VideoMAEv2 features \emph{and} frozen DINOv3 image features to the decoder. As seen in \Cref{tab:ablation_timedino_vis} (100k steps, 384 resolution), using TimeDINO improved $+5.2$ AP over the best VideoMAEv2 variant.

\begin{table}[t]
\vspace{-.7cm}
  \centering
  \caption{\textbf{TimeDINO outperforms VideoMAEv2 on VIS} (experiment in low training regime).}
  \label{tab:ablation_timedino_vis}
  \small
  \setlength{\tabcolsep}{3pt}
  \begin{tabular*}{\columnwidth}{@{\extracolsep{\fill}} l >{\raggedright\arraybackslash}p{4.4cm} c}
    \toprule
    & & \textbf{YTVIS'19} \\
    \textbf{Backbone} & \textbf{Modification} & AP $\uparrow$ \\
    \midrule
    VideoMAEv2 & --- & 56.2 \\
    VideoMAEv2 & Distillation frozen DINOv3 & 58.6 \\
    VideoMAEv2 & +DINOv3 image features & 55.5 \\
    \midrule
    TimeDINO & --- & 63.8 \\
    \bottomrule
  \end{tabular*}
\end{table}

\para{From D4RT to 4RROW.} Tracking improved for 4RROW compared to D4RT. 4D point cloud reconstruction was the same on ScanNet but worse on Sintel. \Cref{tab:ablation_dart_to_arrow} shows why by training following the D4RT training recipe. Moving from a fixed lookup table to Content-Aware Frame Pooling (CAFP) results in a performance drop on Sintel. Moving to TimeDINO then improves performance again, increasing resolution yields another modest improvement. Finally, 4RROW initializes from this TimeDINO H+ @384 checkpoint and co-trains on VIS. This again results in a modest degradation of performance on Sintel only. This demonstrates that CAFP, while adding much needed flexibility during inference, has a larger impact on Sintel 4D point cloud reconstruction than moving to TimeDINO.

\begin{table}[t]
\vspace{-.7cm}
  \centering
  \caption{\textbf{From D4RT to \arrow.} We change one element at a time to get to our full \arrow model from \cref{tab:unified_benchmarks} (last row).}
  \label{tab:ablation_dart_to_arrow}
  \footnotesize
  \setlength{\tabcolsep}{1.5pt}
  \begin{tabular*}{\columnwidth}{@{} l @{\extracolsep{\fill}} c c c cc @{}}
    \toprule
    & & \multicolumn{1}{c}{\textbf{VIS}}
    & \multicolumn{1}{c}{\textbf{3D Tracking}}
    & \multicolumn{2}{c@{}}{\textbf{4D Point Cloud}} \\
    \cmidrule(lr){3-3} \cmidrule(lr){4-4} \cmidrule(l){5-6}
    & \textbf{Time/Cam}
    & \textbf{OVIS}
    & \textbf{TAPVid-3D}
    & \textbf{Sintel} & \textbf{ScanNet} \\
    \textbf{Method}
    & \textbf{Anchor}
    & AP $\uparrow$
    & AJ $\uparrow$
    & $L_1 \downarrow$ & $L_1 \downarrow$ \\
    \midrule
    VideoMAE G (D4RT)          & Lookup & --   & 0.212 & 0.768 & 0.028 \\ %
    VideoMAE G                 & CAFP   & --   & 0.220 & 1.024 & 0.026 \\ %
    TimeDINO H+                & CAFP   & --   & 0.220 & 0.980 & 0.026 \\ %
    TimeDINO H+ (@384)         & CAFP   & --   & 0.226 & 0.925 & 0.027 \\ %
    \midrule
    \arrow (Ours) & CAFP   & 57.5 & 0.225 & 0.962 & 0.026 \\ %
    \bottomrule
  \end{tabular*}
\end{table}

\para{CAFP or Fourier.} An alternative to CAFP is using a Fourier-based time embedding using interpolation to handle variable-length inference. \Cref{tab:ablation_cafp_fourier} show that this yields inferior results across the board. This suggests that it is easier for the decoder to link frames using a direct fingerprint (CAFP) than using a more indirect Fourier representation.

\begin{table}[t]
  \centering
  \caption{\textbf{CAFP outperforms Fourier Frame-Time Embeddings}}
  \label{tab:ablation_cafp_fourier}
  \small
  \setlength{\tabcolsep}{3pt}
  \resizebox{\columnwidth}{!}{%
  \begin{tabular}{@{} l ccc c cc @{}}
    \toprule
    & \multicolumn{3}{c}{\textbf{Video Instance Seg.} (AP $\uparrow$)}
    & \multicolumn{1}{c}{\textbf{3D Track.}}
    & \multicolumn{2}{c}{\textbf{4D Point Cloud}} \\
    \cmidrule(lr){2-4} \cmidrule(lr){5-5} \cmidrule(l){6-7}
    & \textbf{YTVIS'19} & \textbf{YTVIS'21} & \textbf{OVIS}
    & \textbf{TAPVid-3D}
    & \textbf{Sintel} & \textbf{ScanNet} \\
    \textbf{Method}
    & AP $\uparrow$ & AP $\uparrow$ & AP $\uparrow$
    & AJ $\uparrow$
    & $L_1 \downarrow$ & $L_1 \downarrow$ \\
    \midrule
    Fourier & 64.9 & 58.9 & 35.9 & 0.146 & 0.927 & 0.042 \\ %
    CAFP    & 67.2 & 60.3 & 38.4 & 0.154 & 0.844 & 0.040 \\ %
    \bottomrule
  \end{tabular}%
  }
\end{table}

\para{RoPE variants.} \Cref{tab:ablation_rope} ablates several RoPE variants. No temporal RoPE yields the worst results. Adding temporal RoPE on top of spatial RoPE (DINOv3 uses 100\% of its channels for spatial RoPE) improves results. Separating temporal and spatial RoPE channels works better, and training RoPE frequencies using STRING~\cite{schenck2025string} works best.

\begin{table}[t]
  \centering
  \caption{\textbf{Effect of Temporal RoPE.} Using half of the channels for spatial and the other half for temporal RoPE improves results. Also training frequencies STRING works best.}
  \label{tab:ablation_rope}
  \small
  \setlength{\tabcolsep}{3pt}
  \resizebox{\columnwidth}{!}{%
  \begin{tabular}{@{} l ccc cc}
    \toprule
    & & & \multicolumn{1}{c}{\textbf{3D Tracking}}
    & \multicolumn{2}{c}{\textbf{4D Point Cloud}} \\
    \cmidrule(lr){4-4} \cmidrule(lr){5-6}
    & \textbf{\% Spatial}
    & \textbf{\% Temporal}
    & \textbf{TAPVid-3D}
    & \textbf{Sintel} & \textbf{ScanNet} \\
    \textbf{Method} & \textbf{Channels} & \textbf{Channels}
    & AJ $\uparrow$
    & $L_1 \downarrow$ & $L_1 \downarrow$ \\
    \midrule
    RoPE    & 100 & 0  & 0.163 & 0.995 & 0.036 \\ %
    RoPE    & 100 & 50 & 0.192 & 0.966 & 0.035 \\ %
    RoPE    & 50 & 50  & 0.191 & 0.924 & 0.033 \\ %
    STRING  & 50 & 50  & 0.200 & 0.911 & 0.034 \\ %
    \bottomrule
  \end{tabular}
  }
  \vspace{-.4cm}
\end{table}

\section{Conclusion}

In this work, we presented \arrow, demonstrating that 4D reconstruction, 3D point tracking, and video instance segmentation can be unified within a single feedforward network. By coupling a time-aware video encoder and sequence-level instance queries with pointwise decoders for geometry and segmentation, \arrow jointly predicts scene structure, motion, and object masks across variable frame counts. Together, these predictions isolate moving instances, track their trajectories over time, and aggregate visible observations across frames from a single monocular video. 
Overall, \arrow provides a compact and scalable foundation for unified geometric and semantic understanding of dynamic real-world scenes.
\section{LLM Usage Statement}
\label{sec:llm_statement}

In this work, large language models were used strictly in an assistive capacity to edit and refine author-produced content. Specifically, these tools assisted with polishing manuscript prose and structure, refining the related work section and citations, editing author-written code and figure scripts, and providing reviewer-style feedback on drafts of the manuscript. No LLMs or generative AI tools were used to formulate research ideas, hypotheses, claims, or conclusions; to design, execute, or analyze experiments; or to create or annotate datasets. All AI-assisted refinements were verified by the authors, who take full responsibility for all submitted content.

{
    \small
    \bibliographystyle{ieeenat_fullname}
    \bibliography{main,main_d4rt}
}

\end{document}